\documentclass[letterpaper]{article} % DO NOT CHANGE THIS
\usepackage{aaai2027}  % DO NOT CHANGE THIS
\usepackage[hyphens]{url}  % DO NOT CHANGE THIS
\usepackage{graphicx} % DO NOT CHANGE THIS
\usepackage{natbib}  % DO NOT CHANGE THIS AND DO NOT ADD ANY OPTIONS TO IT
\usepackage{caption} % DO NOT CHANGE THIS AND DO NOT ADD ANY OPTIONS TO IT
\usepackage{booktabs}
\usepackage{multirow}
\usepackage{amsmath}
\usepackage{amssymb}

\newcommand{\mj}{\mathcal{M}_{\mathcal{J}}}
\newcommand{\mf}{\mathcal{M}_{\mathcal{F}}}
\newcommand{\ours}{KEVA}

\title{Listening to the Motion: Audio-Conditioned Kinematic Verification\\for Robust Audio-Visual Segmentation}
\author{
    Haojie Hu\textsuperscript{\rm 2}\equalcontrib,
    Senda Chen\textsuperscript{\rm 2}\equalcontrib,
    Ying Shen\textsuperscript{\rm 2}\corresponding,
    Lin Zhang\textsuperscript{\rm 1,2}
}
\affiliations{
    \textsuperscript{1}IEIT SYSTEMS (Beijing) Co., Ltd.\\
    \textsuperscript{2}School of Computer Science and Technology, Tongji University, Shanghai, China\\
    \{2351493,2411498,yingshen,cslinzhang\}@tongji.edu.cn
}

\begin{document}

\maketitle

\begin{abstract}
Audio-visual segmentation (AVS) requires precise pixel-level localization of sounding objects. The emerging vision-centric paradigm improves boundary delineation but remains dependent on static visual saliency, causing salient yet silent objects to be segmented without dynamic verification. Direct optical-flow integration can instead introduce background and camera dynamics. To address both failures, we introduce Kinematic Evidence Verification for Audio-Visual Segmentation (\ours{}), which verifies visual motion against audio before initializing object queries. At its core lies Spectral--Kinematic Alignment (SKA), a cross-modal filter that uses pooled audio features to probe the optical-flow field. Audio--motion affinity highlights dynamics compatible with the sounding event while suppressing static distractors and unrelated motion. Object queries are then initialized from verified regions, while a zero-initialized residual branch preserves visual appearance under weak motion and a lightweight boundary head sharpens segmentation contours. Across AVSBench, consistent improvements over a matched Vision-Centric Transformer (VCT) reference are obtained, including a 5.90-point Jaccard gain on the multi-source subset. Matched ablations, correspondence interventions, and hard-case evaluations confirm that audio-conditioned verification excels under deceptive saliency.
\end{abstract}

\section{Introduction}

AVS aims to localize sounding objects at the pixel level by jointly reasoning over visual appearance and audio cues \citep{zhou2022avs,guo2025avis}. Unlike coarse-grained sound-source localization \citep{hu2020discriminative,chen2023soundmotion}, AVS demands precise boundary delineation of sound-producing objects, serving as a cornerstone for multimodal applications ranging from intelligent video editing to embodied systems. Audio was used as the primary query by early audio-centric approaches \citep{zhou2022avs,li2023catr,gao2024avsegformer}, but boundary localization often remained imprecise because compact audio representations carry limited spatial information.

\begin{figure}[t]
  \centering
  \includegraphics[width=0.96\columnwidth]{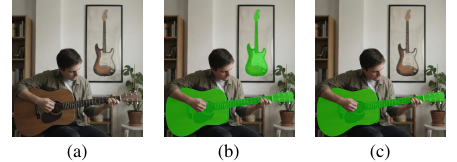}
  \caption{(a) AVS localizes sounding objects. (b) VCT selects a silent poster under static visual bias. (c) \ours{} uses audio--motion alignment to recover the active source with a complete contour under competing saliency.}
  \label{fig:teaser}
\end{figure}

Recently, vision-centric AVS has shifted object-query construction to visual saliency, with audio retained only for auxiliary conditioning during decoding \citep{huang2025vct}. Despite improved boundary quality, this design leads to a critical failure mode: salient but silent regions can dominate the segmentation in cluttered or dynamic scenes. Figure~\ref{fig:teaser} illustrates this failure. Audible events originate from vibration rather than static visual prominence, yet the same static bias persists under silenced or mismatched audio \citep{li2025avsrobust,sun2024avsbias,wang2024teso}.

Incorporating motion cues such as optical flow appears to be a natural remedy, drawing inspiration from video object segmentation \citep{tokmakov2017learning,yang2021collaborative}. Counterfactual learning and textual prompts can also reduce source ambiguity \citep{zha2025icf,lee2025ssp}. However, naive audio-visual-motion fusion introduces irrelevant background dynamics and obscures the correlation between sound production and object motion \citep{liu2024ufe}. Effective AVS therefore requires visual motion to be tested against audio rather than concatenated directly. Since stationary sounding objects may offer no observable kinematics, the benefit of motion verification necessarily diminishes in this regime; appearance priors must therefore be retained whenever aligned motion is weak, spatially diffuse, or unreliable under camera motion.

To bridge these gaps, we propose \ours{} as a framework grounded in audio-conditioned motion verification. Its core module, SKA, uses pooled audio features to probe the optical-flow field and compute a spatial audio--motion affinity. This cross-modal filter activates regions compatible with the soundtrack while suppressing static distractors and uncorrelated background motion.

To leverage this dynamic prior, Motion-Prompted Query Generation (MPQG) initializes object queries from verified motion anchors, steering the model toward active sounding sources rather than silent saliency. Motion is added to the visual features through a residual branch whose weight $\alpha$ starts at zero, so training begins from the vision-only model and motion is used only as far as it helps; when nothing moves, the visual features keep their appearance cues. A lightweight boundary head then predicts object edges from high-resolution features to sharpen the mask outline.

The main contributions are summarized as follows:
\begin{itemize}
    \item A motion-aware verification formulation is introduced for AVS via SKA, where audio features act as a spatial probe filtering optical flow before localization, suppressing static visual bias and unrelated motion.
    \item A coarse-to-fine framework integrates verified query initialization (MPQG) with a complementary boundary head: verified motion anchors queries, zero-initialized residual gating retains appearance for stationary sources, and high-resolution features refine object contours.
    \item A controlled five-seed evaluation yields consistent gains over a matched visual-query reference on every AVSBench subset, including 5.90 $\mj$ and 3.48 $\mf$ on the multi-source subset. Correspondence interventions, same-backbone controls, and hard-case evaluations further support motion verification under source ambiguity and competing visual saliency.
\end{itemize}

\section{Related Work}

\subsection{Audio-Centric AVS}
Early audio-centric AVS used pixel-wise audio-visual interaction (TPAVI) to inject audio semantics into visual features \citep{zhou2022avs}. Transformer variants such as AVSegFormer, COMBO, and CATR retrieve visual context with audio queries \citep{gao2024avsegformer,yang2024cooperation,li2023catr}, alongside generative and foundation-model extensions \citep{hao2024improving,chen2024cpm,liu2024bavs,mo2023avsam,wang2024gavs}. Recent works also align visual features toward audio-responsive regions or filter unsupported audio elements \citep{liu2025ravs,liu2025ddeseg}, yet none filters optical flow to initialize object queries on verified motion.

\subsection{Vision-Centric AVS}
Recent work has shifted to a vision-centric perspective. VCT generates object queries from visual features through prototype learning \citep{huang2025vct}, with extensions to instance segmentation \citep{guo2025avis}, foundation-model priors \citep{mo2023avsam}, and counterfactual learning \citep{zha2025icf}. Yet static visual saliency can still assign masks to silent objects \citep{sun2024avsbias,wang2024teso}. In vision-language reasoning, AIM-CoT and ADROIT adaptively select when to incorporate visual evidence \citep{Li_2026_ADROIT,li-ma-2026-aim}. Our formulation instead tests whether observed dynamics support the soundtrack before localization.

\subsection{Motion Cues in Audio-Visual Learning}
Audio--kinematic synchrony benefits sound localization, separation, correspondence learning, and video object segmentation \citep{zhao2019sound,gan2020music,hu2020discriminative,chen2023soundmotion,tokmakov2017learning,yang2021collaborative}. Other work studies physical plausibility in 3D assets \citep{wu2026visual}, uncertainty in pedestrian attribute recognition \citep{lou2026uncertainty}, and sensor trajectory smoothness \citep{zhang2026dypsi}. In AVS, UFE may admit unrelated flow \citep{liu2024ufe}, while SSP pairs flow with text \citep{lee2025ssp}. \ours{} instead filters dense motion with audio before query placement, without text prompts.

\begin{figure*}[!t]
  \centering
  \includegraphics[width=\textwidth]{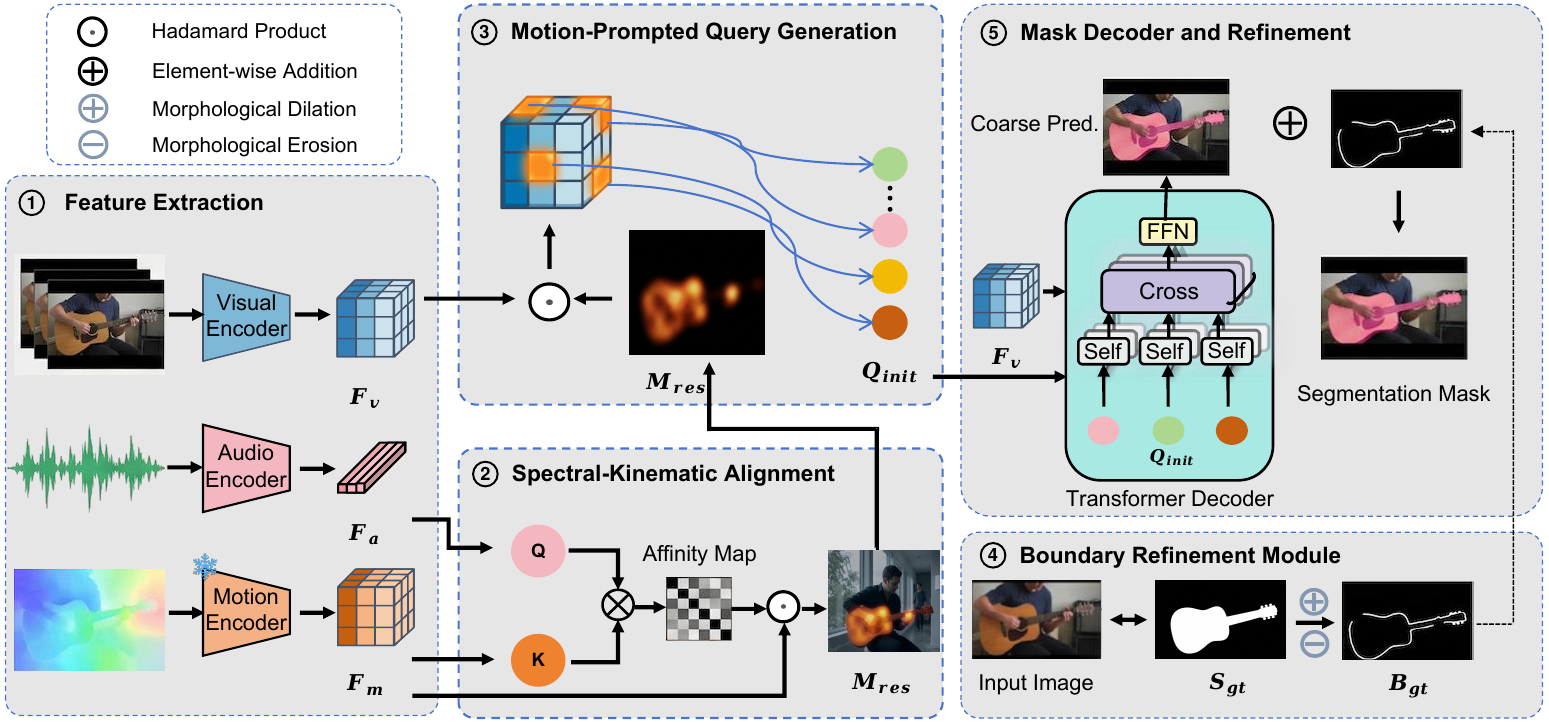}
  \caption{\textbf{Overall architecture of \ours{}.} Five stages are shown: (a) feature extraction produces $\mathbf{F}_v$, $\mathbf{F}_a$, and $\mathbf{F}_m$; (b) SKA filters $\mathbf{F}_m$ with $\mathbf{F}_a$ to form $\mathbf{M}_{res}$; (c) MPQG modulates $\mathbf{F}_v$ and samples $\mathbf{Q}_{init}$ from verified locations; (d) the boundary head predicts contours from pixel features; and (e) the decoder fuses coarse masks with contours into $\mathbf{S}$.}
  \label{fig:framework}
\end{figure*}

\section{Methodology}

\paragraph{Overview.}
Given a video and synchronized audio, \ours{} extracts visual, audio, and adjacent-frame flow features, filters motion by audio compatibility via SKA, initializes object queries from verified regions while retaining visual appearance under weak motion, and refines contours with a lightweight boundary head (Figure~\ref{fig:framework}).

\subsection{Problem Formulation}

Let $\mathcal{V} \in \mathbb{R}^{T \times H \times W \times 3}$ denote a $T$-frame video of height $H$ and width $W$, and let $\mathcal{A}$ denote its synchronized audio. A dense mask $\mathbf{S} \in \{0,1\}^{T \times H \times W}$ is predicted for every frame, with positive pixels restricted to actively sounding objects. For Audio-Visual Semantic Segmentation (AVSS), a class is also assigned to each sounding region. Unlike coarse localization, the prediction must exclude visually prominent but silent regions at pixel level. The problem is bounded to synchronized audio--video input: kinematics supplies spatial evidence about activity, while semantic identity must still be inferred from visual and audio representations; optical flow alone cannot determine which object is sounding.

Motion tests a visual hypothesis rather than replacing appearance. Its spatial response is useful only when compatible with synchronized audio; otherwise camera movement, silent actors, and background dynamics become distractors. The kinematic field is therefore filtered by SKA before influencing query placement, and no claim is made that visible motion is necessary for identifying every sounding source.

Verification and boundary recovery are assigned distinct roles. Coarse features are processed by SKA and MPQG to identify sounding regions and initialize object queries, whereas local contours are recovered by the boundary head from high-resolution embeddings. A zero-initialized residual path preserves visual content under weak motion, while query locations remain ranked by the motion gate. Absent motion therefore limits verified guidance rather than restoring unconstrained visual query selection. This ordering separates deciding where a source is active from recovering its precise spatial extent.

\subsection{Multimodal Feature Extraction}

The visual representation $\mathbf{F}_v \in \mathbb{R}^{B \times C \times \frac{H}{32} \times \frac{W}{32}}$ is extracted by a hierarchical Swin Transformer \citep{liu2021swin}. It carries the object identity and scene context required by the query decoder. A multi-scale deformable-attention (MSDeformAttn) pixel decoder fuses the feature pyramid into high-resolution embeddings $\mathbf{F}_{pixel} \in \mathbb{R}^{B \times C \times \frac{H}{4} \times \frac{W}{4}}$ \citep{cheng2022masked}; these embeddings are reserved for recovering spatial detail after localization. The synchronized waveform is converted to a log-mel spectrogram and encoded by frozen VGGish \citep{hershey2017cnn}. Global average pooling yields $\mathbf{F}_a \in \mathbb{R}^{B \times C}$, a compact scene-level description of the soundtrack. It supplies event semantics without spatial localization.\looseness=-1

Frozen priors are taken from the Semantic Segment Anything Model (Semantic-SAM) and shared across matched comparisons, isolating the motion pathway from visual supervision \citep{li2023semanticsam}.

Dense optical flow is estimated between adjacent frames by frozen Recurrent All-Pairs Field Transforms (RAFT) \citep{teed2020raft}. The magnitude $\mathbf{M}=\|\mathbf{f}_{out}\|_2$ is projected by a two-layer motion encoder and downsampled to align with $\mathbf{F}_v$, yielding $\mathbf{F}_m \in \mathbb{R}^{B \times C \times \frac{H}{32} \times \frac{W}{32}}$. This field deliberately contains no semantic label: it describes where change occurs and is subsequently verified against audio before it can affect queries. RAFT remains frozen; precomputed flow is used for core-model evaluation, whereas end-to-end timing includes online extraction.

\subsection{Spectral--Kinematic Alignment}

SKA functions as a discriminative motion filter. Instead of passive concatenation, the audio representation interrogates the kinematic field so that only compatible motion is retained. Let $N_m = \frac{H}{32} \times \frac{W}{32}$ be the number of spatial locations. The pooled audio feature $\mathbf{F}_a$ is projected to a query $\mathbf{Q} \in \mathbb{R}^{B \times 1 \times C}$, while flattened $\mathbf{F}_m$ is projected to keys $\mathbf{K} \in \mathbb{R}^{B \times N_m \times C}$. Their scaled correlation defines the audio-conditioned spatial affinity used for verification
\begin{equation}
    \mathbf{A} = \mathrm{Softmax}\!\left(\frac{\mathbf{Q}\mathbf{K}^{\top}}{\sqrt{d_k}\cdot\tau}\right) \in \mathbb{R}^{B \times 1 \times N_m}.
    \label{eq:ska_affinity}
\end{equation}
With $d_k{=}C$ denoting the key dimension and $\tau$ initialized to $1.0$, reshaping $\mathbf{A}$ to the motion grid yields the spatial gate
\begin{equation}
    \mathbf{M}_{res} = \mathrm{Reshape}(\mathbf{A}) \odot \mathbf{F}_m ,
    \label{eq:ska_gate}
\end{equation}
where $\odot$ denotes broadcast element-wise multiplication. The resonance map $\mathbf{M}_{res} \in \mathbb{R}^{B \times C \times \frac{H}{32} \times \frac{W}{32}}$ retains locations favored by audio and attenuates remaining dynamics. Because the softmax normalizes over spatial locations ($12{\times}12{=}144$ at $384{\times}384$), candidate motions compete by audio compatibility rather than flow magnitude alone. No value token is pooled back into the audio stream; the output remains a spatial field whose sole purpose is to rank localization evidence. Here \emph{spectral} denotes the log-mel origin of $\mathbf{F}_a$, and \emph{kinematic} denotes the flow field $\mathbf{F}_m$; SKA performs audio-conditioned spatial selection rather than modeling onset-level physical synchrony or source separation.

\begin{figure}[t]
  \centering
  \includegraphics[width=0.76\columnwidth]{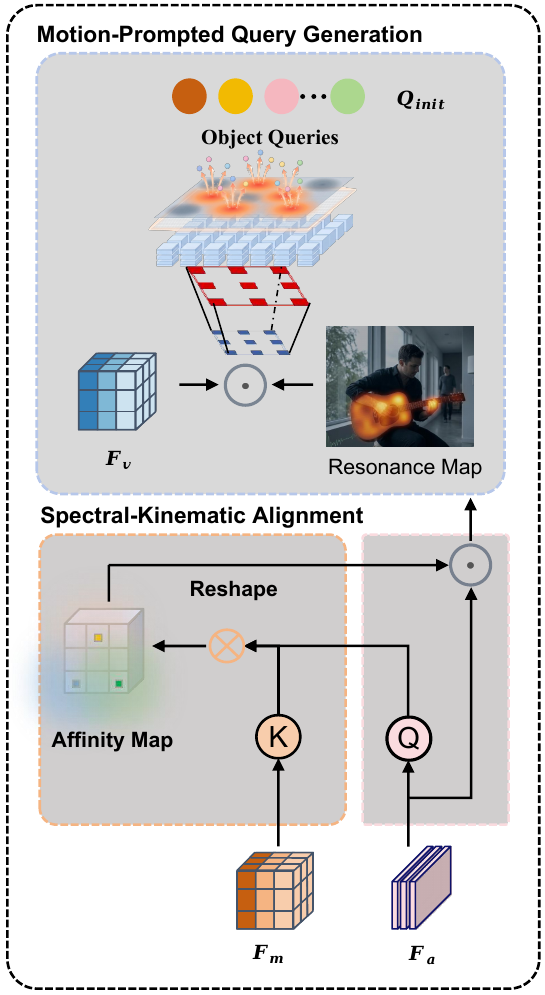}
  \caption{\textbf{Details of SKA and MPQG.} (Bottom) SKA correlates audio query $\mathbf{Q}$ with kinematic keys $\mathbf{K}$ and gates $\mathbf{F}_m$ by their spatial affinity to produce $\mathbf{M}_{res}$. (Top) MPQG uses $\mathbf{M}_{res}$ to modulate $\mathbf{F}_v$ and sample $\mathbf{Q}_{init}$ from verified locations; weak responses retain visual content.}
  \label{fig:modules}
\end{figure}

\subsection{Motion-Prompted Query Generation}

Static query initialization may attend to salient but silent regions in cluttered scenes. MPQG therefore introduces the verified resonance map at the first decoder layer, before self-attention can reinforce an incorrect visual hypothesis. A $1{\times}1$ convolution and sigmoid convert $\mathbf{M}_{res}$ into the dense gate $\mathbf{G}=\sigma(\mathrm{Conv}_{1\times1}(\mathbf{M}_{res}))$. Projection yields the residual visual update applied before query sampling:
\begin{equation}
    \tilde{\mathbf{F}}_v = \mathbf{F}_v + \alpha \cdot (\mathbf{F}_v \odot \mathbf{G}).
    \label{eq:mpqg}
\end{equation}
The learnable scale $\alpha$ is initialized to zero, so optimization begins from the established visual representation rather than an uncalibrated motion response. Initial queries $\mathbf{Q}_{init} \in \mathbb{R}^{N_q \times C}$ are sampled from $\tilde{\mathbf{F}}_v$ at the top-$N_q$ locations ranked by $\mathbf{G}$. No explicit switch restores prototype-based query ranking (PPQG) when motion is weak; however, because $N_q{=}100$ of the 144 grid cells are kept and each query carries visual content from $\mathbf{F}_v$, a diffuse gate leaves most locations eligible and decoder cross-attention localizes by appearance as in VCT. In our matched control, SKA modulates $\mathbf{F}_v$ via Eq.~\ref{eq:mpqg} before unchanged PPQG; MPQG instead selects $\mathbf{G}$-ranked anchors under the same budget.

\subsection{Boundary-Aware Mask Decoding}

The verified localization path summarized in Figure~\ref{fig:modules} remains too coarse to recover contours directly. Its localization prior is therefore complemented by a standard lightweight boundary head over $\mathbf{F}_{pixel}$:
\begin{equation}
    \hat{\mathbf{B}} = \sigma\big(\mathrm{Conv}_{1\times1}(\mathrm{ReLU}(\mathrm{BN}(\mathrm{Conv}_{3\times3}(\mathbf{F}_{pixel}))))\big),
\end{equation}
where $\sigma$ is the sigmoid function and BN is batch normalization. The target boundary is generated online from the ground-truth segmentation mask via morphological dilation minus erosion, $\mathbf{B}_{gt}=(\mathbf{S}_{gt}\oplus\mathcal{K})-(\mathbf{S}_{gt}\ominus\mathcal{K})$, using a $3{\times}3$ structuring element $\mathcal{K}$.

The Transformer decoder refines $\mathbf{Q}_{init}$ through self- and cross-attention over the visual pyramid. Refined queries are projected to mask embeddings and correlated with $\mathbf{F}_{pixel}$ to produce coarse probabilities $\mathbf{S}_{coarse}$. Boundary probabilities enter at quarter resolution as $\mathbf{S}=\mathrm{Clamp}(\mathbf{S}_{coarse}+\lambda_{fuse}\hat{\mathbf{B}},0,1)$ with learned $\lambda_{fuse}$, followed by bilinear upsampling. The boundary head never selects the sounding instance; it refines object contours only after SKA and MPQG have localized the source.

End-to-end training minimizes the joint objective
\begin{equation}
    \mathcal{L} = \lambda_{cls}\mathcal{L}_{cls} + \lambda_{mask}\mathcal{L}_{mask} + \lambda_{dice}\mathcal{L}_{dice} + \lambda_{bnd}\mathcal{L}_{bnd}.
\end{equation}
Here $\mathcal{L}_{cls}$ is query classification cross-entropy, $\mathcal{L}_{mask}$ and $\mathcal{L}_{dice}$ supervise the masks, and $\mathcal{L}_{bnd}$ is weighted binary cross-entropy on $\hat{\mathbf{B}}$, with validation-selected weights $\lambda_{cls}{=}2.0$, $\lambda_{mask}{=}5.0$, $\lambda_{dice}{=}5.0$, and $\lambda_{bnd}{=}1.0$.

\section{Experiments}

\subsection{Experimental Setup}

All three AVSBench subsets are evaluated under their official train/validation/test splits without re-splitting \citep{zhou2022avs}. Single Sound Source Segmentation (S4) contains 4,932 videos, Multiple Sound Source Segmentation (MS3) contains 424 videos, and AVSS extends the task to semantic masks over 70 sounding categories plus background. Mean Jaccard index $\mj$ and segmentation F-score $\mf$ follow the official protocols, with category-aware AVSS aggregation. Contours are evaluated separately with Boundary F-measure \citep{perazzi2016davis} and Boundary IoU \citep{cheng2021boundaryiou} (tolerance $0.5\%$ of image diagonal).

An ImageNet-21K Swin-Base backbone, frozen VGGish encoder, identical cached Semantic-SAM priors, and $384{\times}384$ inputs are used throughout. Official frozen RAFT weights pretrained only on optical-flow data (never on AVSBench, without semantic labels) extract adjacent-frame flow; flow is precomputed unless noted. Audio is resampled to 16 kHz; log-mel spectra use a 25 ms window, a 10 ms hop, and 64 mel bins. The shared feature width is 256, and the two-layer decoder uses 100 object queries. Horizontal flips are applied jointly to frames, masks, and optical flow.

All models are implemented in PyTorch and trained with batch size 8 using AdamW (initial learning rate $10^{-4}$, weight decay 0.05, polynomial decay power 0.9) for 45K, 40K, and 45K iterations on S4, MS3, and AVSS, with random horizontal flipping and color jitter. Runtime is profiled on one NVIDIA A100 (80 GB, FP16, batch size 1; 100 warm-up and 1,000 timed iterations). Hyperparameters are fixed on validation data, with neither test-time augmentation nor ensembling during evaluation.

For controlled attribution, our five-seed VCT retraining under this shared protocol is denoted Visual Query Reference (VQR). VQR and every matched variant share identical visual and audio inputs, cached priors, decoder, optimization schedule, training budget, and five paired seeds (0--4) pairing data order and initialization wherever architectures permit; tables report the mean and sample standard deviation. Because all variants share supervision and optimization, any change in localization can be traced directly to the stated verification, initialization, or contour-refinement operation.

\begin{table*}[t]
\centering
\small
\setlength{\tabcolsep}{6pt}
\begin{tabular}{l c c cc cc cc}
\toprule
\multirow{2}{*}{Method} & \multirow{2}{*}{Venue} & \multirow{2}{*}{Backbone} & \multicolumn{2}{c}{S4} & \multicolumn{2}{c}{MS3} & \multicolumn{2}{c}{AVSS} \\
\cmidrule(lr){4-5}\cmidrule(lr){6-7}\cmidrule(lr){8-9}
 & & & $\mj$ & $\mf$ & $\mj$ & $\mf$ & $\mj$ & $\mf$ \\
\midrule
TPAVI \shortcite{zhou2022avs} & ECCV'22 & PVT-v2 & 78.70 & 87.90 & 54.00 & 64.50 & 29.80 & 35.20 \\
AQFormer \shortcite{huang2023discovering} & IJCAI'23 & PVT-v2 & 81.60 & 89.40 & 61.10 & 72.10 & -- & -- \\
CATR \shortcite{li2023catr} & MM'23 & PVT-v2 & 81.40 & 89.60 & 59.00 & 70.00 & 32.80 & 38.50 \\
AVSC \shortcite{liu2023cmcm} & MM'23 & PVT-v2 & 80.60 & 88.20 & 58.20 & 65.10 & -- & -- \\
AVSegFormer \shortcite{gao2024avsegformer} & AAAI'24 & PVT-v2 & 82.10 & 89.90 & 58.40 & 69.30 & 36.70 & 42.00 \\
GAVS \shortcite{wang2024gavs} & AAAI'24 & ViT-B & 80.10 & 90.20 & 63.70 & 77.40 & -- & -- \\
AVSBG \shortcite{hao2024improving} & AAAI'24 & PVT-v2 & 81.70 & 90.40 & 55.10 & 66.80 & -- & -- \\
CAVP \shortcite{chen2024unraveling} & CVPR'24 & ResNet-50 & 78.80 & 88.90 & 55.80 & 67.10 & 30.40 & 35.30 \\
UFE \shortcite{liu2024ufe} & CVPR'24 & PVT-v2 & 83.20 & 90.40 & 62.00 & 70.90 & -- & -- \\
COMBO \shortcite{yang2024cooperation} & CVPR'24 & PVT-v2 & 84.70 & 91.90 & 59.20 & 71.20 & 42.10 & 46.10 \\
BAVS \shortcite{liu2024bavs} & TMM'24 & Swin-B & 82.70 & 89.80 & 59.60 & 65.90 & 33.60 & 37.50 \\
CPM \shortcite{chen2024cpm} & ECCV'24 & ResNet-50 & 81.40 & 90.50 & 59.80 & 71.00 & 34.50 & 39.60 \\
TeSO \shortcite{wang2024teso} & ECCV'24 & Swin-B & 83.30 & 93.30 & 66.00 & 80.10 & 39.00 & 45.10 \\
SelM \shortcite{li2024selm} & MM'24 & PVT-v2 & 83.50 & 91.20 & 60.30 & 71.30 & 41.30 & 46.90 \\
AVSBias \shortcite{sun2024avsbias} & MM'24 & Swin-B & 83.30 & 93.00 & 67.20 & 80.80 & 44.40 & 49.90 \\
ICF \shortcite{zha2025icf} & ICCV'25 & PVT-v2 & \underline{86.63} & \underline{93.51} & 64.38 & 75.39 & 45.03 & 51.28 \\
SSP \shortcite{lee2025ssp} & ICCV'25 & Swin-B & 85.40 & 93.30 & \underline{72.30} & \underline{84.60} & 50.10 & 54.50 \\
VCT \shortcite{huang2025vct} & CVPR'25 & Swin-B & 86.20 & 93.40 & 67.60 & 81.40 & \underline{51.20} & \underline{55.50} \\
\midrule
\textbf{\ours{}} & -- & Swin-B & \textbf{87.42} & \textbf{95.10} & \textbf{73.50} & \textbf{84.88} & \textbf{51.98} & \textbf{56.33} \\
\bottomrule
\end{tabular}
\caption{\textbf{Comparison with prior methods on AVSBench.} Published rows list point estimates reported by their respective sources (including VCT); \ours{} reports the five-seed mean under our matched protocol. Best and second-best values are bold and underlined. Causal attribution uses the matched five-seed VQR retraining in Table~\ref{tab:attribution}.}
\label{tab:benchmark}
\end{table*}

\subsection{Comparison with Prior Work}

Table~\ref{tab:benchmark} contextualizes performance across audio-centric, vision-centric, and motion-aware systems. Because encoders and training protocols differ across published rows, causal attribution relies on the matched five-seed VQR retraining in Table~\ref{tab:attribution}, whose means match VCT's published values.

On S4, \ours{} obtains 87.42 $\mj$ and 95.10 $\mf$, exceeding VQR by 1.22 and 1.70 points. Verified dynamics still remove distracting background responses when only one source is annotated in cluttered scenes, although the margin is smaller than under multi-source competition. On MS3, 73.50 $\mj$ and 84.88 $\mf$ are obtained, improving VQR by 5.90 and 3.48 points and exceeding SSP without textual prompts. This larger margin matches SKA's intended role when several visible objects remain plausible candidates.

On AVSS, which couples localization with 70-way semantic classification, \ours{} exceeds VQR by 0.78 $\mj$ and 0.83 $\mf$ with the exact same ordering on every paired seed, since kinematic verification refines spatial localization while category identity remains primarily governed by visual and audio features. Across all five paired seeds, hierarchical paired 95\% confidence intervals for $\Delta\mj$ exclude zero: $[1.03,1.41]$ on S4, $[5.01,6.79]$ on MS3, and $[0.53,1.03]$ on the AVSS subset.

\subsection{Ablation Studies}

The source of the 5.90-point MS3 gain is isolated through matched functional controls. VQR and all variants share identical architecture, inputs, priors, decoder, budget, and five paired seeds; only the specified verification, query-initialization, or boundary operation changes.

\begin{table*}[t]
\centering
\small
\setlength{\tabcolsep}{4.5pt}
\begin{tabular}{l cc cc cc}
\toprule
\multirow{2}{*}{Configuration} & \multicolumn{2}{c}{S4} & \multicolumn{2}{c}{MS3} & \multicolumn{2}{c}{AVSS} \\
\cmidrule(lr){2-3}\cmidrule(lr){4-5}\cmidrule(lr){6-7}
 & $\mj$ & $\mf$ & $\mj$ & $\mf$ & $\mj$ & $\mf$ \\
\midrule
VQR (five-seed VCT retraining) & 86.20$\pm$0.08 & 93.40$\pm$0.07 & 67.60$\pm$0.26 & 81.40$\pm$0.21 & 51.20$\pm$0.10 & 55.50$\pm$0.11 \\
Boundary head only & 86.55$\pm$0.09 & 94.02$\pm$0.10 & 68.30$\pm$0.25 & 82.05$\pm$0.18 & 51.45$\pm$0.10 & 55.86$\pm$0.11 \\
Motion verification (SKA-gated PPQG) & 86.83$\pm$0.09 & 94.05$\pm$0.09 & 70.45$\pm$0.23 & 82.80$\pm$0.19 & 51.64$\pm$0.09 & 55.96$\pm$0.10 \\
Verified querying (SKA + MPQG) & 87.18$\pm$0.10 & 94.42$\pm$0.10 & 72.65$\pm$0.25 & 83.70$\pm$0.19 & 51.76$\pm$0.10 & 56.06$\pm$0.11 \\
\textbf{Full \ours{}} & \textbf{87.42$\pm$0.10} & \textbf{95.10$\pm$0.10} & \textbf{73.50$\pm$0.29} & \textbf{84.88$\pm$0.20} & \textbf{51.98$\pm$0.11} & \textbf{56.33$\pm$0.13} \\
\bottomrule
\end{tabular}
\caption{\textbf{Matched functional attribution.} All configurations use identical visual and audio inputs, cached priors, decoder, optimization budget, and five paired seeds. The boundary-head control activates contour refinement alone; motion verification passes SKA-gated features through unchanged PPQG; verified querying uses SKA and MPQG without the boundary head; and full \ours{} combines all three.}
\label{tab:attribution}
\end{table*}

The functional controls separate verification, localization, and refinement. Within the motion-verification row, SKA modulates visual features through Eq.~\ref{eq:mpqg} before unchanged PPQG, raising MS3 $\mj$ by 2.85 points (67.60 to 70.45); SKA also transfers to a plain Swin encoder--decoder without prototypes, adding +3.70/+6.22/+5.50 $\mj$ on S4/MS3/AVSS. Verified querying reaches 72.65 without the boundary head, adding another 2.20 points and placing 5.05 of the 5.90-point gain in the verified-motion path. The boundary head alone yields only +0.70 $\mj$, and +0.85 $\mj$ / +1.18 $\mf$ after SKA+MPQG. On dedicated MS3 contour metrics, Boundary F / Boundary IoU rise from 67.20/58.50 (VQR) to 75.10/67.50 (\ours{}), with the boundary head alone contributing +1.90/+2.30 and adding +2.60/+2.90 on top of SKA and MPQG.

Dependence on aligned correspondence is tested next across the five MS3 checkpoints with frames and flow fixed. Replacing paired audio with a label-, duration-, and loudness-matched soundtrack lowers MS3 $\mj$ from 73.50 to 68.40 (mean-audio token: 67.82; silence: 66.55), while pre-decoder gate AUPRC drops from 67.5 to 45.8, pointing accuracy falls from 84.1\% to 63.0\%, and gate energy inside sounding masks drops from 72.8\% to 54.2\%. Shifting flow by +2 frames lowers MS3 $\mj$ to 69.40, cyclic spatial shift gives 68.95, cross-video magnitude-matched flow gives 68.55, and zero test-time flow yields 68.20 (still above VQR's 67.60); RAFT-free frame differences reach 70.95 vs.\ 68.20 without motion. The agreement between pre-decoder gate degradation and final mask loss confirms reliance on aligned audio--motion pairs rather than marginal statistics of either modality alone.

Under matched capacity (within 0.4M parameters, same frozen RAFT flow, same validation tuning allowance), replacing SKA with concatenation+MLP (69.80), element-wise product (70.45), FiLM \citep{perez2018film} (70.92), or bidirectional cross-attention (71.30, using 0.1M more parameters) trails SKA (73.50) by 2.20--3.70 MS3 $\mj$. Audio-guided spatial selection therefore provides a clear advantage beyond added capacity or generic bimodal fusion. In addition, a UFE-style flow-concatenation port under the exact same Swin-B backbone, RAFT flow, PPQG, budget, and five seeds without audio gating obtains 68.88 MS3 $\mj$ (vs.\ 70.45 for SKA-gated PPQG) and drops to 71.45 on static sources beside moving distractors (below VQR's 72.80, vs.\ 83.60 with SKA-gated PPQG).

\begin{figure}[t]
  \centering
  \includegraphics[width=\columnwidth]{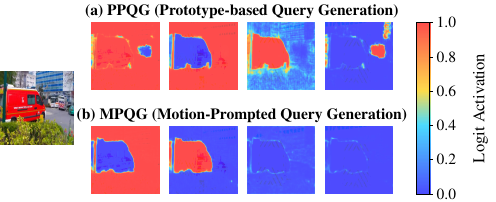}
  \caption{\textbf{Initial query activation maps.} (a) VCT with PPQG spreads activation over salient regions. (b) MPQG concentrates it on the sounding target after verification. Warmer colors indicate stronger activation. All maps precede mask decoding, thereby isolating initial query placement from subsequent contour refinement and final prediction.}
  \label{fig:logit}
\end{figure}

Figure~\ref{fig:logit} visualizes the query effect before any decoder attention, mask projection, or boundary refinement. Top-1/Top-5 anchor recall rise from 71.8/89.4 to 80.1/94.6, distractor hits halve from 17.6\% to 8.7\%, and normalized center distance falls from 6.30 to 4.22. Neither visual-only (70.9 Top-1) nor motion-only (69.4 Top-1, 20.3\% distractor hits) top-$k$ ranking improves over PPQG, confirming that verified motion changes initial query placement rather than merely sharpening masks after decoding.

\subsection{Diagnostic and Qualitative Analysis}

Motion verification is expected to matter most when several visual hypotheses compete for the sounding source.

\begin{table}[t]
\centering
\small
\setlength{\tabcolsep}{4.2pt}
\begin{tabular}{l ccc}
\toprule
Method & S4 $\mj$ & Custom $\mj$ & Drop $\downarrow$ \\
\midrule
AVSegFormer \shortcite{gao2024avsegformer} & 82.10 & 68.45 & 13.65 \\
AVSBias \shortcite{sun2024avsbias} & 83.30 & 75.80 & 7.50 \\
SSP \shortcite{lee2025ssp} & 85.40 & 79.10 & 6.30 \\
VCT \shortcite{huang2025vct} & 86.20 & 75.30 & 10.90 \\
\textbf{\ours{}} & \textbf{87.42} & \textbf{84.15} & \textbf{3.27} \\
\bottomrule
\end{tabular}
\caption{\textbf{Diagnostic evaluation on the Custom-Distractor set.} The 98-video evaluation set covers moving silent distractors, multiple movers, camera motion, weak source motion, and correlated motion. Drop is measured relative to each method's S4 result. The highest custom-set accuracy and smallest degradation are retained by \ours{} under deceptive visual saliency and unrelated dynamics. The set is evaluation-only and remains excluded from training, threshold selection, and model selection.}
\label{tab:distractor}
\end{table}

This regime is tested on Custom-Distractor, 98 evaluation-only clips curated in AVSBench format whose five disjoint strata were fixed prior to evaluation (static sounding sources with moving silent distractors, multiple movers, weak source motion, global camera motion, and correlated motion) and never used for training or model selection.

\begin{figure*}[!t]
  \centering
  \includegraphics[width=\textwidth]{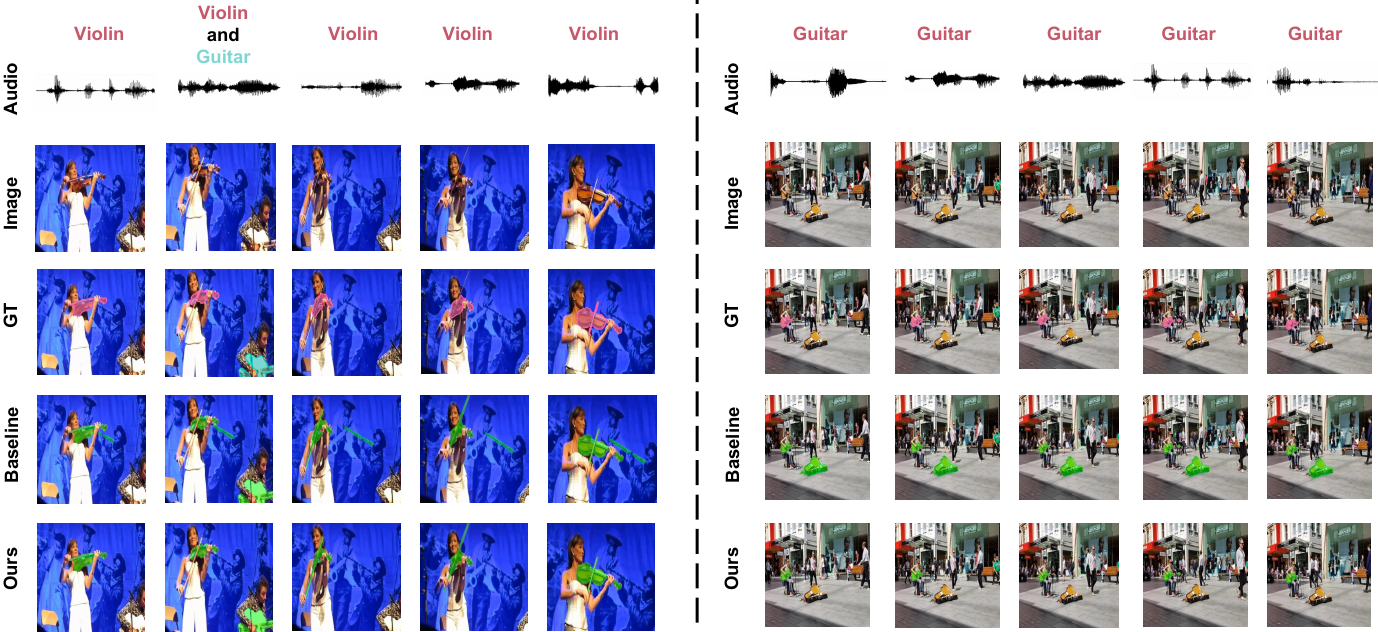}
  \caption{\textbf{Qualitative comparison on AVSBench.} Rows show audio, frames, and masks; columns follow time. (Left) \ours{} tracks active instruments and suppresses silent regions. (Right) VCT selects a salient silent object, whereas \ours{} follows the sounding performer after audio-conditioned motion verification across all frames.}
  \label{fig:qual}
\end{figure*}

In Table~\ref{tab:distractor}, \ours{} retains the highest accuracy (84.15, +8.85 over VCT) and smallest drop from S4 (3.27 vs.\ 6.30 for SSP). Replacing only SKA's audio on Custom-Distractor lowers $\mj$ from 84.15 to 78.21 (matched wrong audio) and 79.03 (mean-audio token, vs.\ VQR 75.30), and from 87.50 to 77.05 and 78.97 on static sources beside moving distractors (VQR 72.80)---a larger drop than overall, confirming audio--motion correspondence beyond generic saliency.

AVSBench-Robust supplies a complementary test with silence, ambient noise, and off-screen sound \citep{li2025avsrobust}. Without negative-audio retraining, \ours{} raises generalized mIoU over VCT from 23.79 to 42.00 on Robust-S4 (G-F 12.33$\to$34.00) and from 47.91 to 61.00 on Robust-MS3 (G-F 33.39$\to$56.00) while lowering false positives (G-FPR 0.193$\to$0.155 and 0.131$\to$0.080), showing stronger rejection of unsupported foreground masks when audio no longer matches the scene. Figure~\ref{fig:qual} illustrates this contrast qualitatively on AVSBench: on the left, \ours{} tracks active instruments as the soundtrack shifts while suppressing silent regions; on the right, VCT selects a salient silent object, whereas \ours{} tracks the sounding performer cleanly.

Stratifying MS3 clarifies where motion verification helps most: the $\mj$ gain over VQR grows from +4.70 to +8.00 with active-source count (2 to 4+ sources) and monotonically from +1.00 in the nearly static quintile (Q1) to +10.70 in the strongest-motion quintile (Q5), where VQR degrades under strong dynamics while \ours{} improves. On Custom-Distractor, the five disjoint strata show a consistent boundary: static sources beside moving silent distractors ($N{=}24$) gain +14.70 (72.80$\to$87.50) because SKA suppresses off-target motion while residual appearance cues remain intact; multiple movers ($N{=}22$) gain +11.70 (74.30$\to$86.00); weak-motion sources ($N{=}18$) and global camera motion ($N{=}17$) each gain +5.10; and correlated motion between semantically similar instances ($N{=}17$) yields the smallest gain (+4.64, 75.96$\to$80.60), delimiting the scope of scene-level audio verification. Absent target motion and misleading distractor motion therefore define distinct operating regimes.

Validation sensitivity confirms stable hyperparameter behavior on MS3: across query budgets $N_q$ from 25 to 144, validation $\mj$ stays between 72.18 and 73.34 (peaking at $N_q{=}100$), and adjacent-frame flow at $12{\times}12$ gives the best accuracy--cost trade-off (3- and 5-frame flow add 11.8--24.6 GFLOPs without improving $\mj$). Excluding frozen RAFT (54.8 GFLOPs online), \ours{} adds 5.8M parameters and 25.5 GFLOPs to VQR (112.4M, 185.0 GFLOPs). Precomputed flow yields 18.0 core-model FPS vs.\ 8.5 end-to-end FPS with online RAFT (VQR: 23.0 FPS), cleanly separating reusable motion extraction from mask decoding.

\section{Limitations}

The observed errors on test clips also expose the operating boundary of \ours{}. When a sounding object is stationary or nearly static (e.g., a parked vehicle sounding its horn), the motion pathway supplies little positive evidence and the improvement correspondingly narrows toward VQR; residual initialization preserves appearance cues but cannot create kinematics that are absent. Severe motion blur and dominant camera dynamics can further degrade optical-flow quality and weaken spatial gating. Moreover, the adjacent-frame flow and scene-level pooled audio design does not explicitly model onset-level acoustic--kinematic synchrony, long-range temporal dependencies, or correlated motion between similar instances; confidence-aware flow estimation and temporally resolved audio--motion reasoning remain natural extensions that retain this verification-first principle.

\section{Conclusion}

We introduced \ours{}, a vision-centric framework for audio-visual segmentation that uses the soundtrack to determine which moving regions should guide object localization. Spectral--kinematic alignment uses audio features to filter optical flow before the model initializes its object queries. These queries retain visual appearance cues when a sounding object moves little, while a lightweight boundary head refines the contours of the predicted mask. Across AVSBench, this approach improves segmentation over a matched visual-query baseline, with larger gains when several objects produce sound or when silent distractors move prominently in the scene. Interventions that disrupt the correspondence between sound and motion weaken localization before mask decoding, indicating that the gains depend on the pairing of the two signals. Conditioning motion on sound at the query stage thus helps distinguish a sounding object from salient distractors, even when a distractor produces the strongest motion in the scene. Tracking this correspondence over longer intervals could help distinguish sources that move together briefly but follow different trajectories over time.

\clearpage
\section*{Acknowledgments}

This work was supported in part by the New Generation Artificial Intelligence-National Science and Technology Major Project under Grant 2025ZD0123701, in part by the National Natural Science Foundation of China under Grants 62672348, 62476202, and 62272343, in part by the Explorers Program of Shanghai (Basic Research Funding) from Shanghai Municipal Science and Technology Commission under Grant 26TS1403800, in part by the Innovation Ecosystem Development Program of Shanghai Municipal Science and Technology Commission under Grant 26510761200, and in part by the Fundamental Research Funds for the Central Universities.

\bibliography{references}

\end{document}